%% file: main.tex
\documentclass{article}
\usepackage{ijcai27}
\usepackage[T1]{fontenc}
\usepackage{times}
\usepackage{soul}
\usepackage{url}
\usepackage[hidelinks]{hyperref}
\usepackage[utf8]{inputenc}
\usepackage[small]{caption}
\usepackage{graphicx}
\usepackage{amsmath}
\usepackage{amsthm}
\usepackage{booktabs}
\usepackage[switch]{lineno}
\usepackage{amssymb}
\usepackage[dvipsnames]{xcolor}
\usepackage{xspace}
\usepackage[font=footnotesize,skip=3pt,subrefformat=parens]{subcaption}
\makeatletter
\DeclareRobustCommand\onedot{\futurelet\@let@token\@onedot}
\def\@onedot{\ifx\@let@token.\else.\null\fi\xspace}

\def\etal{\emph{et al}\onedot}
\makeatother
\newcommand{\citep}[1]{\cite{#1}}   
\newcommand{\citet}[1]{\cite{#1}}

\input{preamble}
\setlist[itemize]{noitemsep,leftmargin=*,topsep=0em}
\setlist[enumerate]{noitemsep,leftmargin=*,topsep=0em}

\usepackage[capitalize]{cleveref}
\crefname{section}{Sec.}{Secs.}\Crefname{section}{Section}{Sections}
\crefname{table}{Tab.}{Tabs.}\Crefname{table}{Table}{Tables}
\AtBeginDocument{\crefname{appendix}{Sec.}{Secs.}\Crefname{appendix}{Section}{Sections}}

\title{GeoMo: Geometry Is Enough for Camera-Motion Recognition}
\author{Zeteng Lin$^{1}$\qquad Xihui Wu$^{1,2}$\qquad Mengyuan Ding$^{3}$\\
$^{1}$The Hong Kong University of Science and Technology (Guangzhou), China\\
$^{2}$Shenzhen University, China\qquad $^{3}$Northeastern University, USA\\
{\normalfont\href{https://huggingface.co/Zeteng/GeoMo}{\includegraphics[height=16pt]{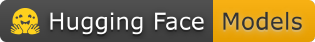}}\hspace{5pt}\href{https://github.com/Lam810/GeoMo}{\includegraphics[height=16pt]{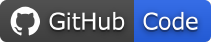}}\hspace{5pt}\href{https://lam810.github.io/papers/geomo/}{\includegraphics[height=16pt]{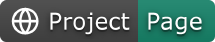}}}
}

\begin{document}
\maketitle

\input{fig/fig1_teaser_geomo}

\input{sec/g0_abstract}
\input{sec/g1_intro}
\input{sec/g2_related}
\input{sec/g3_method}

\input{sec/g4_experiments}

\input{sec/g5_conclusion}

\input{sec/g7_llm_statement}

\bibliographystyle{named}
\bibliography{main}

\clearpage
\label{supp:start}
\input{sec/g8_suppl}
\input{sec/g9_cjsynth}

\end{document}

%% file: preamble.tex
\usepackage{cuted}        
\usepackage{currfile}     
\usepackage{caption}
\usepackage{float}
\usepackage{adjustbox}       
\usepackage{multirow}
\usepackage{xspace}
\usepackage{pifont}
\usepackage{array}
\usepackage{makecell}

\usepackage{graphicx}
\usepackage{enumitem}

\newcommand{\cvb}{GeoMo\xspace}      
\usepackage{afterpage}

%% file: fig/fig1_teaser_geomo.tex
\begin{strip}
  \centering
  \includegraphics[width=\textwidth]{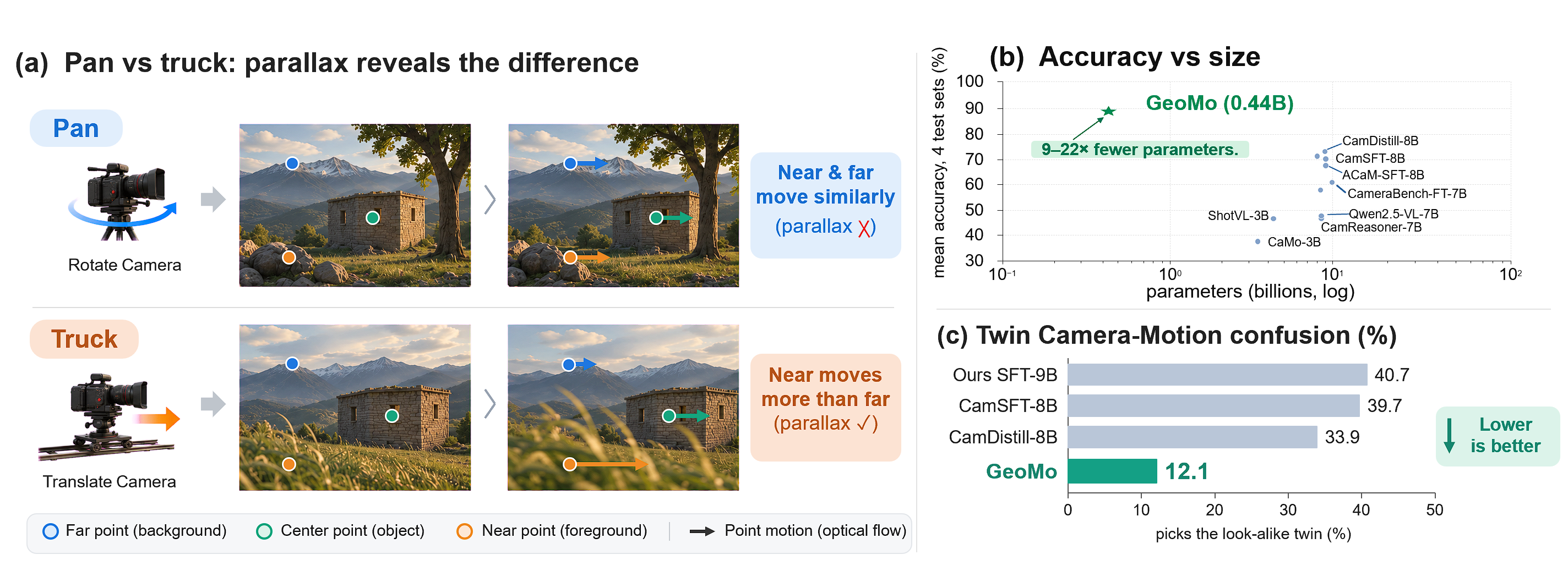} 
  \captionsetup{hypcap=false}
  \captionof{figure}{\textbf{GeoMo measures motion better than CV model and VLMs. It is state of the art on four benchmarks.} (a)~Current methods fail because look-alike pairs differ only in parallax.
(b)~Mean accuracy over the four benchmarks against inference-time parameters.
\cvb lies above every VLM of known size and above every other model shown.
(c)~\cvb is better than the other model. X axis is the confusion rate answered with the parallax-only look-alike twin camera motions.
Our SFT-9B is our fine-tune on the same training data.}
  \captionsetup{hypcap=true}
  \label{fig:teaser}%
\end{strip}

%% file: sec/g0_abstract.tex
\begin{abstract}
Camera motion was first recognised by measuring it, with structure from motion and SLAM.
On CameraBench the best of these, MegaSaM, reaches only $58.2$ mAP. The field then moved to vision-language models
(VLMs) fine-tuned on camera-motion questions. Since then, feed-forward 3D models have learned to recover depth and
camera pose from ordinary video. Recent benchmarks also provide fine-grained labelled clips to train on. The VLMs use these tools
only indirectly. They can still confuse motions distinguished by parallax. On rendered pairs that differ only in
parallax, such as a pan and a truck, they answer with the look-alike twin on $34$ to $41\%$ of questions. We therefore drop
the language model. \cvb measures optical flow, point tracks and the camera trajectory of the frozen 3D model DA3,
and reads them with one temporal convolution. Against eleven VLMs it is best on four benchmarks. It scores $87.8$ on
ShotBench camera movement, $15.6$ points over the best VLM. It scores $88.9$ on the held-out CineTechBench and $82.7$
mAP on CameraBench, gains of $13.6$ and $29.0$. It confuses the twins on $12.1\%$ of questions. It also has $9$ to $22$ times fewer
parameters than the VLMs.
\end{abstract}

%% file: sec/g1_intro.tex
\section{Introduction}
\label{sec:intro}

Camera-motion recognition asks how a shot was filmed, not what it shows. The hard cases are look-alike pairs. A pan
rotates the camera, so near and far points move together. A truck translates it, so near points move faster than far
ones. Tilt and pedestal differ in the same way, and so do zoom and dolly. Parallax is the change of image motion with
depth. Only parallax tells the members of a pair apart (\cref{fig:teaser}a).

Camera motion was first recovered by measuring it. Early systems fitted a global motion model to optical flow or
tracked corners. They read the labels with fixed rules \citep{camhid}. Structure from motion and SLAM later recovered
the full camera trajectory. CameraBench \citep{camerabench} tested six such methods, from COLMAP \citep{colmap} to the
learned MegaSaM \citep{megasam}. The best one reaches $58.2$ mAP on its camera-motion primitives. A Qwen2.5-VL
fine-tuned on about 1{,}400 of its videos comes within five points of it. Since then the field has moved to
vision-language models (VLMs) fine-tuned on camera-motion questions
\citep{shotbench,acam24,camreasoner,camo,camchoreo}. These models now lead the benchmarks.

Two things have changed. First, feed-forward 3D models from 2025, VGGT \citep{vggt} and DA3 \citep{da3}, recover
per-frame depth, pose and focal length from ordinary video. Point trackers such as CoTracker3 \citep{cotracker3}
follow dense points through a whole clip. Second, ACaM \citep{acam24} and CamChoreo \citep{camchoreo} provide
fine-grained labelled clips to train on. Earlier work did not combine the two (\cref{sec:why}). No such labels
existed for the geometry methods, so they read their estimates with fixed rules. Even so, DA3 read by the same rule
already reaches $74.0$ mAP on CameraBench, $15.8$ above MegaSaM. The VLMs train on the new labels, but they see the
new tools only indirectly, as RGB frames or, in CamDistill-8B, as distilled VGGT features.

The evaluated VLMs still confuse some motions that explicit measurements distinguish (\cref{sec:vlmread}). On
CameraBench the fine-tuned VLMs reach 72 to 80 AP on pan but only 42 to 56 on truck. Tilt and pedestal show the same
gap, and so do zoom out and pull out. CJ-Synth has rendered pairs that differ only in parallax. On it, the fine-tuned
VLMs answer with the twin on $34$ to $41\%$ of questions (\cref{tab:twins}).
A model that needs parallax should measure it. A network can read these measurements without a language
model.

\cvb (\cref{sec:model}) is such a network. It has no language model, and its classifier gets no direct RGB
appearance features. For each segment it measures optical flow, point tracks and a global homography in 2D. It also
takes the camera trajectory of DA3 in 3D. DA3 and CoTracker3 are frozen and use their released weights. \cvb
combines the measurements into one token per segment. One temporal convolution mixes neighbouring segments. A
segment head says which motions occur and when. A fixed ontology maps answer options to labels. We added one
component at a time and kept it only if it raised the validation score. Every kept component is then tested by
removal. On the same classifier, measured motion beats appearance by 41 points. The 3D trajectory
lowers twin error by 8 points, as the physics predicts. Adding appearance to motion hurts.

\cvb gives the best result on all four benchmarks (\cref{tab:main}). It is $+15.6$ over the best VLM on ShotBench
camera movement and $+14.4$ on the whole-clip questions of ACaM real. It is $+13.6$ on the held-out CineTechBench and
$+29.0$ mAP on CameraBench. It confuses CJ-Synth twins on only $12.1\%$ of items. It is also smaller and cheaper to
train. With the frozen DA3 and CoTracker3 it has 437\,M parameters, $9$ to $22$ times fewer than the VLMs. It needs
$0.054$ GPU-seconds per question when 12 questions share a video (\cref{tab:supp_cost}). Training takes about $1.2$ GPU-hours,
mostly for one-off features.

\paragraph{Contributions.}
\textbf{(1)}~We explain why camera-motion recognition by measurement works now. Better 3D estimators and fine-grained
training labels appeared, but earlier work did not combine them. The evaluated VLMs remain less reliable on several parallax-sensitive motion pairs (\cref{sec:geomo}).
\textbf{(2)}~\cvb, a small network that reads measured 2D and 3D motion from frozen models. Ablations show that every
trained component is necessary, and give its cost (\cref{sec:model,sec:abl}).
\textbf{(3)}~State-of-the-art accuracy on ShotBench, ACaM, CineTechBench and CameraBench with fewer parameters, less
memory and less training compute than the VLMs (\cref{sec:exp}).

%% file: sec/g2_related.tex
\section{Related work}
\label{sec:related}

\paragraph{Camera motion from measured image motion.}
The motion field of a moving camera has two parts \citep{longuethiggins1980}. The rotational part does not depend on
depth. The translational part scales with inverse depth. Multi-view geometry turns point matches into camera rotation
and translation \citep{hartley2004}. Video indexing systems fitted a parametric global motion model to optical flow
or tracked corners \citep{shitomasi1994,ransac1981}. Some read pan, tilt and zoom from its parameters
\citep{srinivasan1997,bouthemy1999}. Others added vanishing-point perspective to the apparent motion
\citep{marquisbolduc2008} or summarised motion vectors in histograms for shot classification \citep{camhid}. Later,
CNN classifiers learned movement types from film shots \citep{movieshots,mulmove}. Structure from motion
\citep{colmap} and visual SLAM \citep{droidslam,megasam} recover full camera trajectories but no cinematographic
labels. Dense flow and point tracks \citep{farneback,raft,cotracker3} and feed-forward 3D models
\citep{dust3r,vggt,da3} now give image motion, depth and pose from ordinary video.

\paragraph{Camera-motion benchmarks.}
CameraBench \citep{camerabench} defines a taxonomy of camera-motion primitives with a binary protocol. It evaluates
SfM/SLAM methods next to VLMs. ShotBench \citep{shotbench} and its refined option sets \citep{refineshot},
CineTechBench \citep{cinetechbench} and ACaM \citep{acam24} ask multiple-choice questions on film and synthetic clips.
ACaM also gives clean fine-grained labels for training.

\paragraph{Camera-motion VLMs.}
VLMs fine-tuned on camera-motion questions lead these benchmarks. They include ShotVL \citep{shotbench}, the ACaM
fine-tunes \citep{acam24}, CaMo \citep{camo}, CamReasoner with reinforcement learning \citep{camreasoner} and
CamSFT/CamDistill \citep{camchoreo}. CamDistill distils a 3D model into camera tokens. Feng
\etal \citep{cameramotionvqa} add per-second motion headers from a 3D model to the prompt of a VLM. General-purpose
motion methods \citep{motionsight,flow4agent,motionenhancer} target object and scene motion. Cinematography
benchmarks \citep{cinecap,cinematicvqa} treat camera movement as one of many film techniques. \cvb uses no language
model. It reads the motion that the 3D model and the tracker measure.

%% file: sec/g3_method.tex
\section{Motivation and Method}
\label{sec:geomo}

\subsection{Geometric Foundations of Camera Motion}
\label{sec:geometric_foundations}

\begin{figure}
    \centering
    \includegraphics[width=\linewidth]{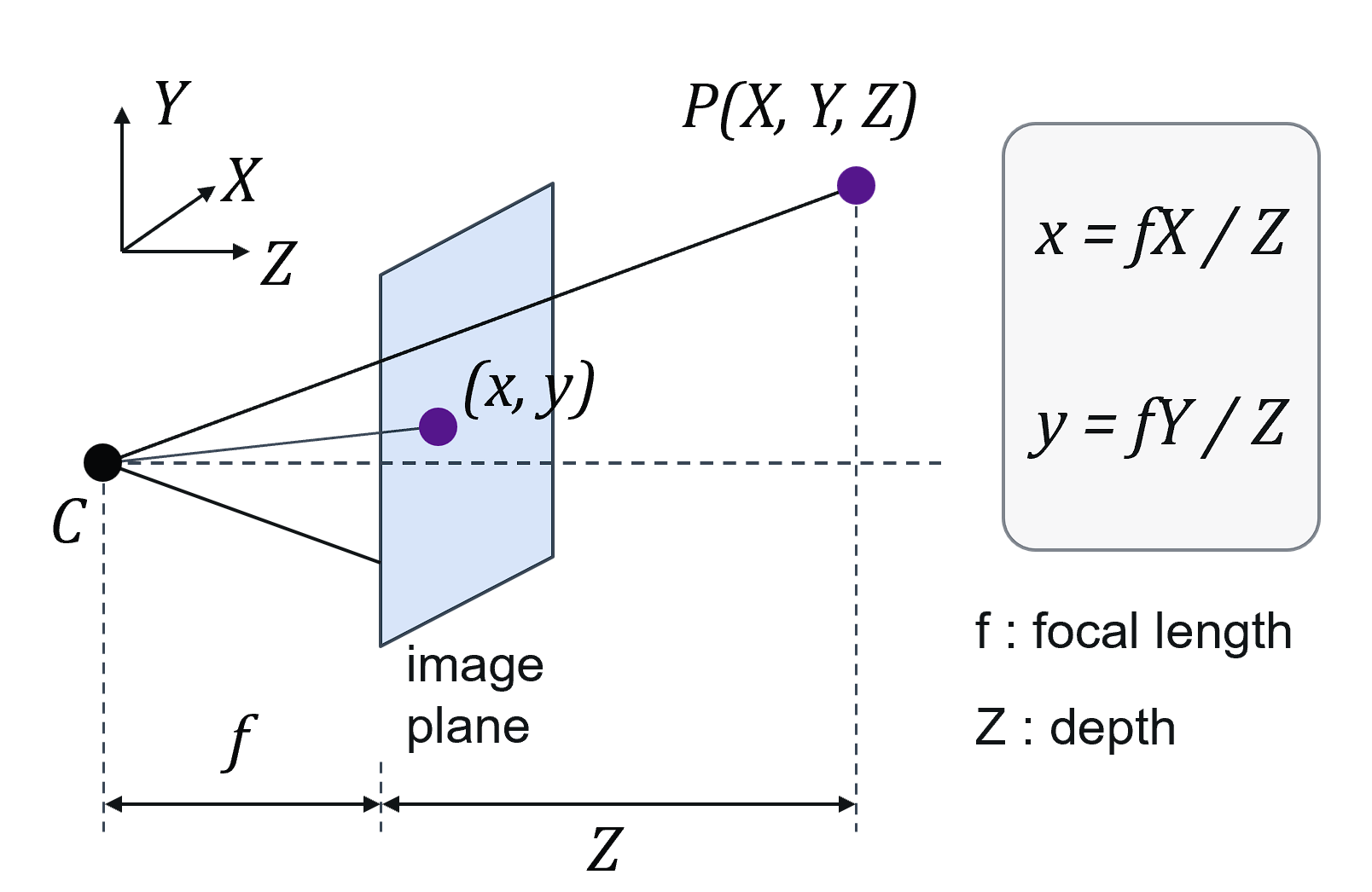} 
    \caption{Geometric Foundations of Camera Motion}
    \label{fig:camera-math}
\end{figure}

Camera-motion recognition is grounded in perspective projection.
Camera rotation, translation, and focal-length changes produce
observable image displacements, providing geometric cues to
the underlying 3D camera motion.

For a pinhole camera (\cref{fig:camera-math}), a 3D scene point
$(X,Y,Z)$ projects onto image coordinates $(x,y)$ according to
\begin{equation}
    x=f\frac{X}{Z},\qquad
    y=f\frac{Y}{Z}
    \label{eq:perspective_projection}
\end{equation}
where $(X,Y,Z)$ denotes the 3D position of a scene point in the
camera coordinate system, $f$ is the focal length, $Z$ is the
scene depth, and $(x,y)$ represents the 2D image coordinates
relative to the principal point.

As shown in \cref{eq:perspective_projection}, camera rotation
and translation change the relative 3D coordinates $(X,Y,Z)$,
while zoom changes the focal length $f$.
These changes produce 2D image motion, measured as optical flow.
However, similar image displacements can arise from different
camera motions. Distinguishing them requires depth-dependent
parallax and 3D geometric information, as illustrated in
\cref{fig:camera-math}.

For example, \textbf{pan and truck} can both cause a static
background to move left or right in the image.
A pan changes the camera's orientation without changing its
position, producing rotational optical flow that is independent
of scene depth at a fixed image location.
In contrast, a truck changes the camera's horizontal position,
producing image velocity inversely proportional to depth $Z$.
Near the image center, their horizontal image velocities
can be expressed as
\begin{equation}
    \underbrace{
        v_x^{\mathrm{pan}}\approx -f\omega_y
    }_{\text{Rotation: depth-independent}}
    \qquad
    \underbrace{
        v_x^{\mathrm{truck}}=-\frac{fV_x}{Z}
    }_{\text{Translation: depth-dependent}}
    \label{eq:pan_truck_motion}
\end{equation}
where $\omega_y$ denotes the camera's horizontal angular
velocity and $V_x$ its horizontal translational velocity,
under the adopted camera coordinate convention.
As shown in \cref{eq:pan_truck_motion}, a truck generally
produces larger image displacements for nearby scene points
than for distant ones, whereas a pan does not produce this
translation-induced, depth-dependent parallax.

\begin{figure*}[t]
\centering
\includegraphics[width=\textwidth]{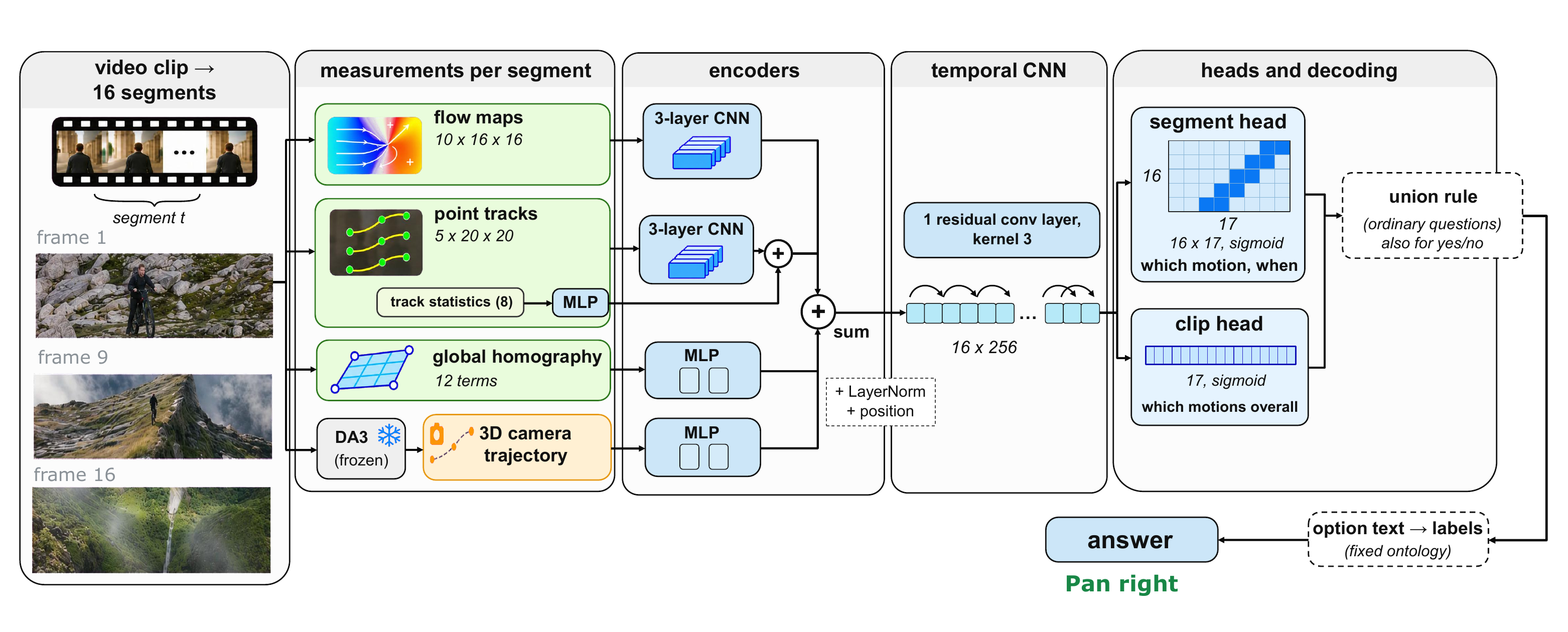} 
\caption{\textbf{GeoMo.}  Each block is tested by removal.}
\label{fig:geomo}
\end{figure*}

\subsection{Why earlier geometry methods failed}
\label{sec:why}
As shown in \cref{eq:perspective_projection,eq:pan_truck_motion},
camera-motion recognition relies on the geometric relationships
among 2D image coordinates $(x,y)$ and their displacements,
focal length $f$, and scene depth $Z$.
However, earlier geometry-based methods faced three major limitations.

\noindent\textbf{(i) Motion models.}
Early video indexing systems typically fitted a single global
transformation, such as an affine transform or homography,
to image motion and identified camera movements such as pan,
tilt, and zoom from its parameters
\citep{srinivasan1997,bouthemy1999}.
However, a single homography can exactly describe image motion
only under specific geometric conditions, such as pure camera
rotation or a planar scene \citep{hartley2004}.
As shown in \cref{eq:pan_truck_motion}, image velocity induced
by translation is proportional to $1/Z$.
A single global transformation therefore cannot generally
capture the depth-dependent parallax in non-planar scenes.
Since 2025, feed-forward 3D foundation models such as VGGT
\citep{vggt} and DA3 \citep{da3} have enabled the estimation
of scene depth $Z$, camera pose, and focal length $f$
in a single forward pass, providing new capabilities
for recovering camera motion.

\noindent\textbf{(ii) Geometric estimators.}
Structure from Motion (SfM) and Simultaneous Localization and
Mapping (SLAM) can recover 3D geometry and camera motion,
but typically require geometric estimation and optimization
for each video, making them prone to unstable estimates
in low-texture or low-parallax scenes.
CameraBench \citep{camerabench} evaluated six such methods.
COLMAP \citep{colmap} fails to converge on some videos,
while the best-performing method, MegaSaM \citep{megasam},
achieves only $58.2$ mAP (\cref{tab:eras}).
When scene depth varies little, the depth-dependent differences
in translational image motion become less pronounced,
making geometric estimation and motion discrimination
more challenging.
Point trackers such as CoTracker3 \citep{cotracker3}
provide scene-point correspondences across consecutive frames,
facilitating the analysis of image motion across
space and time.

\noindent\textbf{(iii) Motion label mapping.}
Even when camera pose and scene depth are recovered,
the geometric measurements must still be mapped to
cinematographic motion categories.
For example, distinguishing pan from truck requires
jointly interpreting camera angular velocity,
translational velocity, and their depth-dependent effects.
Earlier methods typically relied on manually designed
fixed thresholds.
For instance, CameraBench \citep{camerabench} determines
motion categories from the relative camera pose between
the first and last frames, making it difficult to accommodate
complex cinematographic movements.
Datasets such as ACaM \citep{acam24} and CamChoreo
\citep{camchoreo} provide finer-grained motion annotations,
enabling models to learn the mapping from geometric
measurements to cinematographic motion categories
directly from data.

\Cref{tab:eras} demonstrates the impact of these advances.
On CameraBench, DA3 achieves $74.0$ mAP using the original
fixed rules, outperforming MegaSaM by $15.8$ points.
With a learned classifier, \cvb further improves performance
by $8.7$ points to $82.7$ mAP, demonstrating that more
reliable geometric estimation and data-driven motion
classification can jointly improve camera-motion recognition.

\begin{table}[t]
\centering
\footnotesize
\setlength{\tabcolsep}{3pt}
\caption{\textbf{Geometry vs.\ VLMs on CameraBench-Binary.}
Mean AP over 15 camera-motion primitives, inference-time
parameters, and GPU inference time.}
\label{tab:eras}
\begin{tabular*}{\columnwidth}{@{\extracolsep{\fill}}llcc@{}}
\toprule
Method  & Params & GPU-s & mAP \\
\midrule
CUT3R \citep{cut3r}  & 0.79\,B & 6.75 & 50.9 \\
MegaSaM \citep{megasam}  & 0.70\,B & 150 & 58.2 \\
VGGT+Rule  \citep{vggt}  & 1.26\,B & 0.44 & 68.9 \\
DA3+Rule  \citep{da3}  & 0.41\,B & 0.35 & 74.0 \\
CameraBench-SFT-7B  & 7\,B & 0.42 & 53.7 \\
\cvb  & 0.44\,B & 0.56 & \textbf{82.7} \\
\bottomrule
\end{tabular*}
\end{table}

\subsection{Where existing VLMs fall short}
\label{sec:vlmread}

\begin{table}[t]
\centering
\footnotesize
\setlength{\tabcolsep}{3pt}
\caption{\textbf{Selected CameraBench-Binary primitives.}
Per-class AP (\%); full results in
\cref{tab:supp_cbprim}.}
\label{tab:cb_pair_ap}
\begin{tabular*}{\columnwidth}{@{\extracolsep{\fill}}lccc@{}}
\toprule
Camera motion & ACaM-SFT-8B & CameraBench-SFT-7B & \cvb \\
\midrule
Pan left       & 80.1 & 79.2 & \textbf{95.5} \\
Truck left     & 43.5 & 42.0 & \textbf{81.2} \\
Tilt up        & 73.5 & 71.1 & \textbf{90.0} \\
Pedestal up    & 27.1 & 30.5 & \textbf{56.2} \\
Zoom out       & 57.5 & 60.4 & \textbf{91.0} \\
Pull out       & 19.3 & 44.4 & \textbf{69.4} \\
\bottomrule
\end{tabular*}
\end{table}

\begin{table}[t]
\centering
\footnotesize
\setlength{\tabcolsep}{3pt}
\caption{\textbf{CJ-Synth look-alike twins} (936 questions). Accuracy and twin
confusion ($\downarrow$, \%), overall and per pair.}
\label{tab:twins}
\begin{tabular*}{\columnwidth}{@{\extracolsep{\fill}}lccccc@{}}
\toprule
 & Acc. & Twin & pan/truck & tilt/ped. & zoom/dolly \\
\midrule
Our SFT-9B & 52.8 & 40.7 & 43.8 & 37.8 & 40.4 \\
CamSFT-8B & 59.0 & 39.7 & 48.4 & 23.4 & 47.4 \\
CamDistill-8B & 65.3 & 33.9 & 46.8 & 19.9 & 34.9 \\
\cvb & \textbf{87.9} & \textbf{12.1} & \textbf{0.4} & \textbf{1.5} & \textbf{34.3} \\
\bottomrule
\end{tabular*}
\end{table}

Vision-language models (VLMs) recognize camera motion directly
from RGB video frames. CameraBench \citep{camerabench} showed
that fine-tuning Qwen2.5-VL on approximately 1,400 videos
already brought its performance close to MegaSaM
(\cref{tab:eras}). However, two limitations remain.

\noindent\textbf{(i) Reliance on 2D image motion.}
VLMs learn to recognize image motion, but identifying its
direction does not necessarily reveal the underlying 3D
camera movement. As shown in \cref{eq:pan_truck_motion},
pan and truck can produce similar 2D motion despite
different depth dependencies.
When video frames are temporally reversed, $94.5\%$
of the direction predictions made by our fine-tuned
SFT-9B (\cref{sec:exp}) change accordingly.
When the original motion is removed by repeating
the middle frame, supervised fine-tuned VLMs lose
$26$ to $67$ percentage points in accuracy
(\cref{tab:supp_frametest}).
These results confirm that VLM predictions depend
substantially on observed image motion, but do not
establish that they correctly infer its 3D cause.

\noindent\textbf{(ii) Limited use of depth-dependent geometry.}
As established in \cref{eq:perspective_projection,eq:pan_truck_motion},
distinguishing visually similar camera motions requires
interpreting image displacement in relation to scene
depth $Z$ and focal length $f$.
To evaluate this ability, we construct CJ-Synth
(\cref{fig:supp_cjsynth}), comprising 78 procedurally
generated 3D scenes and 936 four-choice questions.
Each look-alike motion pair is matched to produce
the same image displacement at the central object,
with the confusable counterpart included among
the answer options.

As shown in \cref{tab:twins}, fine-tuned VLMs still
exhibit up to $40.7\%$ twin confusion.
Pan/truck is particularly challenging, with confusion
rates of up to $48.4$\%.
Even CamDistill-8B, which distills 3D geometric
features from VGGT, confuses pan with truck in
$46.8\%$ of the questions.
Moreover, VLM confusion decreases only weakly
as measured parallax increases (\cref{supp:vlm}),
suggesting that their predictions do not reliably
exploit depth-dependent motion cues. The same pattern appears on real videos in CameraBench (\cref{tab:cb_pair_ap,tab:supp_cbprim}).
For ACaM-SFT-8B, AP drops from $80.1$ for
pan left to $43.5$ for truck left, from $73.5$
for tilt up to $27.1$ for pedestal up, and from
$57.5$ for zoom out to $19.3$ for pull out.
GPT-4o exhibits similar disparities
(\cref{tab:supp_cbprim}). Existing geometry-enhanced VLMs have not fully
resolved this limitation. CamDistill-8B distills
VGGT features into camera tokens but improves
mean accuracy by only $2.6$ points over its
non-distilled counterpart on four benchmarks
(\cref{supp:vlm}). These findings motivate \cvb, which explicitly
measures depth-dependent camera motion, combines
complementary 2D and 3D geometric cues, and learns
their mapping to fine-grained camera-motion labels.

\subsection{\cvb: Geometry-Based Camera-Motion Recognition}
\label{sec:model}

As established in
\cref{eq:perspective_projection,eq:pan_truck_motion},
the image appearance of camera motion is governed by
camera rotation, translation, focal length $f$,
and scene depth $Z$.
\cvb therefore combines 2D motion measurements with
3D geometric estimates. The 2D features describe motion
direction, magnitude, and spatial variation, while
the 3D features estimate camera rotation, translation,
and focal-length changes. These complementary cues
help distinguish cinematographic camera movements.

\paragraph{Geometric measurements.}
As shown in \cref{fig:geomo}, we uniformly sample
16 frames from each video clip and extract four groups
of geometric features. Together, these inputs characterize
camera motion at the pixel, point-trajectory,
global-transformation, and 3D-camera levels.
DA3 and CoTracker3 remain frozen, and only the lightweight
0.94\,M-parameter classifier is trained
(\cref{supp:geomo}).

\noindent\textbf{(i) Optical flow.}
We use Farneback optical flow \citep{farneback}
on a $16\times16$ grid to measure image motion
and its deviation from the mean.
We additionally compute rigid flow by reprojecting
the depth and camera pose estimated by DA3 \citep{da3},
as well as global motion flow predicted by a fitted
homography. These three flow representations
allow the classifier to identify discrepancies
associated with parallax or 3D estimation errors.

\noindent\textbf{(ii) Point tracks.}
CoTracker3 \citep{cotracker3} tracks scene points
on a $20\times20$ grid across frames.
For example, truck motion produces different image
velocities for points at different depths, whereas
the rotational flow of a pan is independent of depth
at a fixed image location
(\cref{eq:pan_truck_motion}).
Compared with frame-to-frame optical flow,
point tracks provide longer-term temporal
correspondences.

\noindent\textbf{(iii) Global homography.}
We estimate a homography using KLT corner tracking
and RANSAC \citep{shitomasi1994,ransac1981},
and extract a 12-dimensional descriptor.
For pure camera rotation, the homography satisfies
$H=K'RK^{-1}$, independently of scene depth.
We therefore use the global homography as a
reference model for explaining 2D image motion.

\noindent\textbf{(iv) 3D camera trajectory.}
DA3 \citep{da3} estimates camera rotation, translation,
and changes in log focal length for each temporal
segment. These estimates are normalized by their
noise levels and accompanied by reliability flags.
The resulting trajectory directly describes camera
motion, helping distinguish look-alike pairs
such as pan/truck and tilt/pedestal.

\paragraph{Temporal encoding and classification.}
Each geometric feature group is processed by a lightweight
encoder. Three-layer CNNs encode optical flow and
track maps, while MLPs process track statistics,
homography descriptors, and 3D camera trajectories.
The encoded features are fused into a 256-dimensional
token for each temporal segment, followed by positional
embeddings and a residual temporal convolution to
model motion variations across adjacent segments. \cvb employs both segment-level and clip-level
classification heads, predicting probabilities for
17 camera-motion categories across 16 segments
and the entire clip, respectively.
For each category, the final clip-level score is
the maximum of the clip prediction and the highest
segment prediction. This union score is used for
every question.

\paragraph{Answer mapping.}
\cvb does not read the question text.
A fixed motion ontology maps answer options to
the 17 camera-motion categories, e.g.,
``yaw left'' to pan left and ``dolly in'' to push in.
Options are scored according to the predicted
probabilities of their corresponding categories.
Yes/no questions use a threshold of $0.5$,
and unmapped categories are counted as incorrect.

\paragraph{Training and evaluation.}
We train \cvb on 8,629 ACaM training clips and
CamChoreo training segments using clip-level binary
cross-entropy plus $0.5$ times segment-level binary
cross-entropy. Horizontal mirroring and temporal
reversal are applied with corresponding label
transformations. Training for 80 epochs requires
approximately 0.03 GPU-hours on an H100. All design choices are made using a held-out validation
set (HV), comprising 739 unused ACaM training clips
and 300 CamChoreo validation clips. The official
benchmarks are evaluated only on the final models.
No CJ-Synth clips are used for training \cvb or
our SFT-9B, model selection, or hyperparameter tuning.

%% file: sec/g4_experiments.tex
\section{Experiments}
\label{sec:exp}

\paragraph{Benchmarks.}
\textbf{ShotBench-CM} consists of 464 camera-motion
recognition questions from ShotBench \citep{shotbench}. \textbf{ACaM} \citep{acam24} contains 1,179 synthetic-video
questions and a real-video test set collected from five
different sources, with results reported separately.
For ACaM real, our main evaluation includes only the
two sources that assess camera motion over an entire
video clip, namely CameraMotionBench and ShotBench,
comprising 813 questions. \textbf{CineTechBench} \citep{cinetechbench} contains
81 questions whose answers correspond to a single
atomic camera motion. Since the video sources do not
overlap with our training data, we use it as a
held-out test set. \textbf{CameraBench} \citep{camerabench} consists of
7,679 yes/no questions from 969 videos and is evaluated
using its official mean Average Precision (mAP).
Since 87.7\% of its answers are ``No'', conventional
accuracy is not sufficiently informative.
All other benchmarks are evaluated using accuracy
in percent on identical test questions. For video frame sampling, benchmark clips follow the
official sampling rule. Training clips instead use
32 uniformly sampled frames from the 5\% to 95\% temporal
range of each video (\cref{supp:geomo}).
Each benchmark is evaluated only once per final model.

\paragraph{Baselines.}
For a fair comparison, we independently evaluate
all VLM baselines on identical test questions,
following their official inference configurations,
prompts, and frame-sampling settings. The camera-motion-specialized models include
ShotVL-3B \citep{shotbench},
CaMo-3B \citep{camo},
CameraBench's fine-tuned Qwen2.5-VL-7B
\citep{camerabench},
ACaM-SFT-8B \citep{acam24},
CamReasoner-7B \citep{camreasoner},
and CamSFT-8B and CamDistill-8B \citep{camchoreo}.
General-purpose VLM baselines include zero-shot
Qwen3.5-9B, Qwen2.5-VL-7B, and GPT-4o. Additionally, we construct our own
SFT-9B baseline by fine-tuning Qwen3.5-9B
on the same training clips as \cvb.
Its training objective combines an answer-level loss
and a segment-level loss, enabling a comparison
between VLM-based and geometry-based approaches
under matched training data.

\begin{table*}[t]
\centering
\footnotesize 
\setlength{\tabcolsep}{6pt}
\caption{\textbf{Main results} on the four benchmarks. Accuracy (\%), CameraBench in official mean AP. ACaM real covers its two whole-clip sources. Our SFT-9B is
Qwen3.5-9B fine-tuned by us on the same training clips as \cvb. }
\label{tab:main}
\begin{tabular*}{\textwidth}{@{\extracolsep{\fill}}llccccc@{}}
\toprule
 & & ShotBench-CM & ACaM real & ACaM syn & CineTechBench & CameraBench \\
 & Parameters & (464) & (813) & (1{,}179) & (81, held-out) & (mAP) \\
\midrule
GPT-4o & undisclosed & 47.4 & 55.0 & 60.4 & 48.1 & 39.0 \\
Qwen3.5-9B, zero-shot & 9B & 51.7 & 60.9 & 65.9 & 64.2 & 49.0 \\
Qwen2.5-VL-7B, zero-shot & 7B & 36.6 & 45.1 & 61.7 & 48.1 & 33.8 \\
ShotVL-3B \citep{shotbench} & 3B & 52.2 & 48.6 & 52.0 & 34.6 & 16.9 \\
CaMo-3B \citep{camo} & 3B & 30.4 & 37.0 & 44.9 & 38.3 & 31.7 \\
CameraBench-SFT-7B \citep{camerabench} & 7B & 48.1 & 56.6 & 61.2 & 65.4 & 53.7 \\
CamReasoner-7B \citep{camreasoner} & 7B & 37.1 & 45.4 & 55.5 & 50.6 & 23.0 \\
ACaM-SFT-8B \citep{acam24} & 8B & 60.6 & 72.8 & 78.7 & 59.3 & 52.0 \\
CamSFT-8B \citep{camchoreo} & 8B & 65.5 & 70.1 & 69.2 & 75.3 & 52.8 \\
CamDistill-8B \citep{camchoreo} & 8B & 72.2 & 74.9 & 70.7 & 72.8 & 55.3 \\
Our SFT-9B  & 9B & 60.4 & 70.2 & 79.2 & 74.1 & 45.5 \\
\midrule
\cvb (ours) & 0.44B & \textbf{87.8} & \textbf{89.3} & \textbf{89.5} & \textbf{88.9} & \textbf{82.7} \\
\bottomrule
\end{tabular*}
\end{table*}

\paragraph{Training and Inference Cost.} The trainable classifier of \cvb contains 
0.94\,M parameters, while the complete inference
system has approximately 437\,M parameters.
On a single H100 GPU, \cvb requires
0.66 GPU-seconds for one question on a new video and 0.054 per question
when 12 questions share it
(\cref{tab:supp_cost}). Training the lightweight classifier requires
only 0.03 H100 GPU-hours per run, while one-time
geometric feature extraction takes approximately
1.1 H100 GPU-hours. In comparison, CamSFT-8B and
CamDistill-8B report approximately 80 H20 GPU-hours
of training for each model \citep{camchoreo},
while CamReasoner-7B requires approximately
40 H200 GPU-hours \citep{camreasoner}.

\subsection{Main results}
\label{sec:main}

\Cref{tab:main} compares all models on identical items. \cvb is above every VLM, $+15.6$ over CamDistill-8B on
ShotBench-CM, $+14.4$ over CamDistill-8B on ACaM real, $+10.3$ over our SFT-9B on ACaM synthetic, $+13.6$ over CamSFT-8B
on held-out CineTechBench and $+29.0$ mAP over CameraBench's own fine-tune on CameraBench. On the CJ-Synth twins it
confuses the members of a pair on $12.1\%$ of questions, against $34$ to $41\%$ for the fine-tuned VLMs
(\cref{tab:twins}). A larger model does not close the gap
(\cref{fig:teaser}b). The 3B to 9B models span $38$ to $73$ points on average, and neither the reasoning of CamReasoner-7B
nor the CameraBench training data of CameraBench-SFT-7B lifts them to the level of a model that measures the motion. On CameraBench, \cvb is also $24.5$ mAP above MegaSaM, the best SfM/SLAM method, and $8.7$ above DA3 read by a fixed
rule (\cref{tab:eras}). CameraBench scores each motion primitive separately (\cref{tab:prim}). The VLMs are weakest on truck, pedestal and
pull out, the translations that differ from pan, tilt and zoom only by parallax, with AP $19$ to $56$ against $72$ to
$80$ on pan and push in. \cvb gains most there, by $20$ to $38$ points, and on roll.



\begin{figure*}[tp]
\centering
\includegraphics[width=\textwidth,trim=0 310.3bp 0 0,clip]{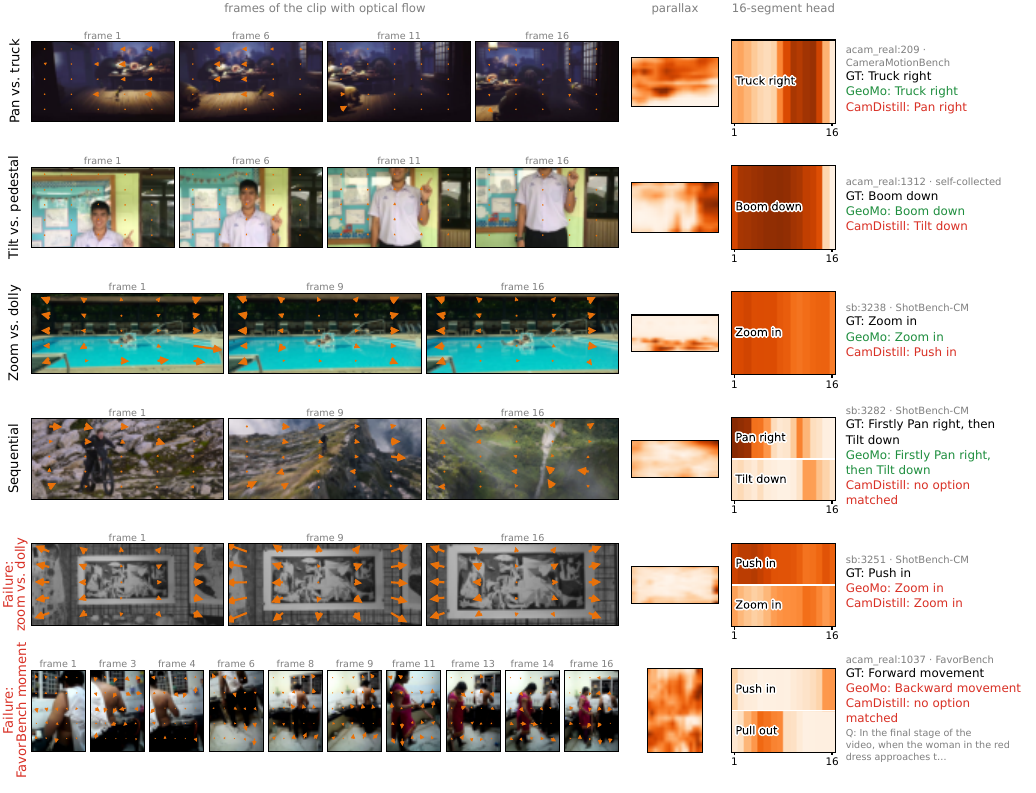}\par\nointerlineskip
\includegraphics[width=\textwidth,trim=0 73.2bp 0 190bp,clip]{fig/geomo_qual.pdf}
\caption{\textbf{Qualitative results.} Each row shows frames with optical flow, the parallax map, \cvb's 16-segment head for the relevant classes,
and the answers. The parallax map is the observed flow minus the best global homography. Rows 1 and 2: \cvb is right, CamDistill-8B wrong. Row 3: \cvb fails on a flat wall, where a push in
looks like a zoom in.}
\label{fig:qual}
\end{figure*}


\subsection{Ablation Studies}
\label{sec:abl}

\paragraph{Incremental ablation.}
We start from a single input and progressively add
different geometric components, retaining each component
only when its performance improvement exceeds run-to-run
variation. All experiments use the same data, training
recipe, and model selection criteria.
\Cref{tab:effabl} reports the recognition accuracy and
inference cost at each step, with paired confidence
intervals.
In these experiments, the 3D camera trajectories
are jointly provided by DA3 and VGGT \citep{da3,vggt}. Motion information is more important than RGB
appearance information.
On ShotBench-CM, motion features outperform appearance
features by approximately 41 percentage points.
Using only 2D motion features, the model achieves
81.7\% accuracy on ShotBench-CM with just 27\,M
parameters and 0.22 GPU seconds per clip,
outperforming all evaluated VLMs. Further incorporating 3D camera trajectories improves
the distinction between rotation and translation,
reducing confusion between look-alike motion pairs
by 8.2 percentage points.
This is consistent with the geometric relationship
in \cref{eq:pan_truck_motion}, where rotational flow
is independent of depth, while translational flow
depends on $1/Z$.
Adding 2D motion measurements to the 3D trajectory
further improves ACaM Real accuracy by 2.4 percentage
points. Adding RGB
appearance features instead reduces accuracy by
5.8 and 4.2 percentage points on ShotBench-CM
and ACaM Real, respectively.

\paragraph{Component removal.}
The final \cvb uses only DA3 as its 3D geometric
estimator, achieving performance comparable to the
best-performing combination while reducing the
parameter count to approximately one-quarter
and GPU inference time to about one-half.
We further remove each retained component and
reintroduce previously rejected component. The 3D camera trajectory
contributes the most.
Removing it decreases accuracy by 4.8 and
5.0 percentage points on ShotBench-CM and
ACaM Real, respectively, and reduces CameraBench
mAP by 8.9 points.
Optical flow, point tracks, and homography are also
important as a group, indicating that the performance
gains of \cvb primarily arise from the complementarity
between 2D and 3D geometric information. The temporal CNN improves ACaM Real accuracy by
2.0 percentage points and segment-level F1 by
5.8 points. Data augmentation with well-defined
motion-label transformations, including horizontal
mirroring and temporal reversal, also provides
effective improvements.
In contrast, adding object-motion streams,
auxiliary losses, more training data, or VGGT
\citep{vggt} as a second 3D estimator yields
no reliable performance gains. On CameraBench, a learned model using only Farneback
optical flow and KLT homography achieves 72.1 mAP.
Adding CoTracker3 and DA3 further improves performance
by 10.6 mAP points, reaching 82.7 mAP.
In contrast, a model relying solely on SigLIP2
appearance features achieves only 23.0 mAP.

\begin{table}[t]
\centering
\footnotesize
\setlength{\tabcolsep}{2.2pt}
\caption{\textbf{Input ablation: accuracy and cost.}
HV is the validation score, the rest is accuracy in percent. ACaM real uses all five real sources, 1{,}385
questions. Params include frozen encoders. GPU-s is per-clip H100 time. The search arms use DA3+VGGT.}
\label{tab:effabl}
\begin{tabular*}{\columnwidth}{@{\extracolsep{\fill}}lccccc@{}}
\toprule
Inputs & Params & GPU-s & HV & SB-CM & ACaM real \\
\midrule
RGB only (SigLIP2)
    & 94\,M & 0.02 & .463 & 40.4 & 37.0 \\
2D motion only
    & \textbf{27\,M} & 0.22 & .724 & 81.7 & 68.5 \\
3D only (pooled)
    & 1.67\,B & 0.79 & .709 & 83.2 & 71.7 \\
3D + temporal CNN
    & 1.67\,B & 0.79 & .727 & 85.0 & 71.9 \\
2D + 3D
    & 1.69\,B & 1.01 & .760 & 86.1
    & 74.3 \\
\quad + Objects
    & 1.69\,B & 1.00 & .755 & 87.0
    & \textbf{74.5} \\
\quad + Objects + RGB
    & 1.79\,B & 1.02 & .751 & 81.2
    & 70.3 \\
\midrule
\cvb{} (2D + DA3)
    & 0.44\,B & 0.56 & \textbf{.763}
    & \textbf{87.8} & 73.1 \\
\bottomrule
\end{tabular*}
\end{table}



\subsection{Robustness}
\label{sec:robust}

The segment head of \cvb shows which motion it detects in which segment (\cref{fig:qual}).

\paragraph{Removing the motion removes the answer.} With one
repeated frame, which has no motion, \cvb falls from $87.8$ to $25.6$ on ShotBench-CM and from $73.1$ to $26.5$ on five-source ACaM real (1,385 questions),
close to chance. The fine-tuned VLMs lose $26$ to $67$ points in the same test (\cref{tab:supp_frametest}). CamSFT-8B and
CamDistill-8B then describe every clip as static. Training our SFT-9B with 64 frames instead of 16 raises held-out
ACaM accuracy by only $0.7$ points, which is not significant.

\paragraph{Reversing time should reverse it.} On time-reversed clips of ShotBench-CM and all five sources of ACaM real, $83.7\%$ of its direction answers flip to the opposite direction, so accuracy
on the original labels drops to $19.4$ and $24.2$. Shuffling the order of the segments costs under one point, with $86.7$
and $72.7$ on five-source ACaM real, because most clips contain one motion.

\paragraph{Twin errors fall as parallax grows.} We binned the 468 twin pairs of CJ-Synth by the measured parallax of
the translating member. The twin confusion of \cvb falls as parallax grows, with a logistic slope of $-0.55$.
For our SFT-9B the slope is flat at $+0.06$, and its 95\% CI includes zero. CamSFT-8B and CamDistill-8B reach
slopes of only $-0.10$ and $-0.16$, one sixth to one third of the slope of \cvb. A linear probe on the decision state of our SFT-9B
is trained with 5-fold cross-validation grouped by scene. It separates the two members of a pair on $86.5\%$ of CJ-Synth clips, against $98.3\%$ for \cvb. Its answers still pick
the twin $40.7\%$ of the time. The cue is inside the VLM, but its answers barely use it. \Cref{supp:vlm} gives the
confidence intervals.

\paragraph{GeoMo is robust to the tested source removals.} CineTechBench shares no source with our training data
(\cref{tab:supp_prov}). On it, \cvb scores $88.9$, $+14.8$ over our SFT-9B trained on the same clips. The paired 95\% CI of this gain is $4.9$ to $24.7$ points. On all 118 items with media it scores $68.4$ against $60.7$ (\cref{tab:supp_ct}). On 820 CamChoreo test clips never used in training or selection,
\cvb scores $83.1$ against $70.0$ for our SFT-9B, and it confuses look-alike twins on $7.8\%$ of
items against $19.7\%$. On 1{,}869 segment-level questions of the same split, \cvb scores $84.1$ against $67.4$ (\cref{tab:supp_cc}). The paired 95\% CIs of the two gains are $9.8$ to $16.2$ and $14.4$ to $19.0$ points. Retraining without the 1{,}677 clips that share sources
with the benchmarks changes no score beyond noise (\cref{tab:supp_srcrm}).



%% file: sec/g5_conclusion.tex
\section{Conclusion}
\label{sec:conclusion}

Our experiments show that vision-language models, even with
fine-tuning, knowledge distillation, and increased scale,
still struggle to exploit depth-dependent parallax to distinguish
visually similar camera motions. \cvb combines
explicit 2D motion measurements with 3D camera geometry in a
lightweight neural network and outperforms the evaluated
VLMs across four benchmarks and on look-alike camera-motion pairs,
with 9 to 22 times fewer parameters and about
1.2 GPU-hours of training.

%% file: sec/g7_llm_statement.tex
\section*{Use of AI} 
We used LLM-based tools in three ways. \textbf{Writing.} Claude Fable 5.2 helped format the LaTeX and polish the wording. All text was written by the authors, who checked every claim and number against the experiment logs. 
 \textbf{Code and
experiments.} Claude Opus 5.5 ran parts of the training, evaluation, and analysis code under the authors'
supervision.
\textbf{Figures.} The schematic in \cref{fig:geomo} and the illustrations in \cref{fig:teaser} were drafted with OpenAI's GPT-image-2 model from author-written prompts and then checked, rebuilt, and corrected using PPTx by the
authors. All plots, including \cref{fig:teaser}b and c, and all data figures are produced from logged results.
The VLMs in \cref{tab:main} are evaluated baselines and were not used to write the paper. No LLM generated data labels or
benchmark answers, and all references were checked by the authors.

%% file: sec/g8_suppl.tex
\clearpage
\onecolumn
\raggedbottom
\appendix
\section*{Supplementary material}


\section{Evaluation protocols}
\label{supp:bench}

\paragraph{Media availability.}
Videos are available for 1,462 of the 1,464 ACaM real-test questions.
The five-source evaluation in \cref{tab:source} uses 1,385 questions.
Of the other 79 CineTech-sourced questions, 77 have available videos.

\paragraph{Score computation.}
For VLMs with Yes/No scores, the ranking score is
$s(\text{yes})-s(\text{no})$.
For \cvb, we use the union scores defined in Section~3.4 of the main paper.
The same scores are used for AP and ROC-AUC.
mAUC is the unweighted mean of per-primitive ROC-AUC.
Accuracy and balanced accuracy use the predicted binary answers.

\paragraph{Statistical analysis.}
Unless noted otherwise, results for our trained models are averaged over three runs.
We compute 95\% bootstrap confidence intervals (CIs).
Model comparisons use paired evaluation items.
A difference is statistically inconclusive if its CI includes zero.

\paragraph{Validation notation.}
HV-A denotes the single-motion ACaM validation clips.
HV-C denotes the CamChoreo validation clips with segment labels.

\paragraph{Label examples.}
\Cref{fig:supp_labels} illustrates the motion labels.

\afterpage{%
\begin{figure}[H]
\centering
\includegraphics[width=\linewidth,height=0.82\textheight,keepaspectratio]{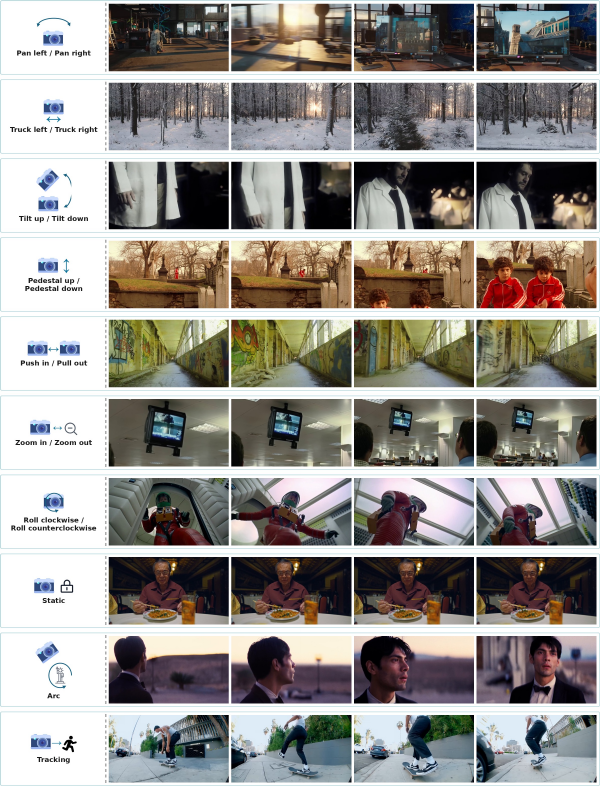} 
\caption{Examples of ten camera-motion families.
Each row shows an icon and four frames from an ACaM real test clip.
Directional labels share a row.
The rows show pan, truck, tilt, pedestal, push in or pull out, zoom, roll, static, arc, and tracking.}
\label{fig:supp_labels}
\end{figure}
\clearpage}

\section{\cvb implementation details}
\label{supp:geomo}

\paragraph{Frame selection.}
\cvb and our SFT-9B use the same cache of 32 frames per clip.
Each cached frame is 256 pixels wide.
For benchmark clips, we follow the official ACaM sampling rule.
We start at frame 0 and use a stride of $\lfloor n/32\rfloor$, where $n$ is the number of video frames.
The geometric inputs use cached-frame indices
0, 2, 4, 6, 8, 10, 12, 14, 17, 19, 21, 23, 25, 27, 29, and 31.

\paragraph{Segment inputs.}
\begin{itemize}[leftmargin=*,itemsep=1pt]
\item \emph{Flow maps.}
Each segment has a $10\times16\times16$ flow map.
Two channels contain Farneback flow from the selected frames.
Two contain the flow after subtracting its spatial mean.
The other six contain observed flow, rigid flow rendered from DA3 depth and pose, and homography-rendered flow.
Each field contributes two channels.
The flow encoder uses three convolutional layers with 32, 64, and 128 channels.
Global average and max pooling are followed by a linear projection to 256 dimensions.

\item \emph{Point tracks.}
We run CoTracker3 in offline mode.
We initialize a $20\times20$ point grid at frame 0 and add a $10\times10$ grid at frame 8.
Each segment produces a $5\times20\times20$ track map.
Its channels contain displacement (2), visibility (1), and the visibility-weighted residual from the mean displacement (2).
The track encoder uses the same CNN architecture as the flow encoder.
An MLP encodes eight track statistics.
Three are the residual median, 90th percentile, and mean.
The others are the surviving-track fraction and similarity-transform translation (two components), rotation and log scale.
We add the MLP output to the track CNN output.

\item \emph{Global homography.}
A $12\to256\to256$ MLP encodes the homography descriptor.
The descriptor includes translation, rotation, log scale, shear, anisotropy, and two perspective terms.
It also includes the inlier ratio, the median and 90th-percentile residuals, and the surviving-point count divided by 400.

\item \emph{3D trajectory.}
For each segment, we construct an 18-dimensional vector from the DA3-LARGE-1.1 estimates.
It contains rotation (3), translation (3), and the change in log focal length (1).
We normalize these seven values by their estimated noise levels.
The vector also contains a reliability flag, DA3 clip confidence, and a tool-presence flag.
The remaining eight dimensions are reserved for a second 3D model and are zero in \cvb.
An MLP maps the vector to 256 dimensions.
\end{itemize}

\paragraph{Feature fusion and temporal encoding.}
For each of the 16 temporal segments, we encode the optical flow, point tracks, global homography, and DA3 camera trajectory into 256-dimensional feature vectors. The encoder outputs are summed, followed by LayerNorm and learned positional embeddings. A 256-to-256 linear projection and a single residual temporal convolution with kernel size 3 are then applied to capture local temporal dependencies. The final GeoMo architecture uses only one temporal convolution layer.

\paragraph{Inputs for ablations.}
The appearance ablation uses frozen SigLIP2 features with 49 vision tokens per frame and no text tower.
The camera/object ablation separates camera-induced flow from residual object motion with a subject mask.
It also uses camera--subject relation statistics.

\paragraph{Prediction heads and answer scoring}
GeoMo employs a segment-level classification head and a clip-level classification head, both predicting probabilities over 17 camera-motion categories. The segment head applies a linear projection followed by sigmoid activation to each temporal token. The clip head produces clip-level predictions from temporally aggregated features. For each motion category, the final prediction score is the maximum of its clip-level probability and the highest segment-level probability. A fixed motion ontology maps answer options to the corresponding camera-motion categories. GeoMo does not directly process question text.

\paragraph{Training objective.}
 The final model is optimized using clip-level binary cross-entropy and segment-level binary cross-entropy, with a relative weight of 0.5 for the segment-level loss. No additional auxiliary yes/no loss is used in the final configuration. DA3 and CoTracker3 remain frozen throughout training, and only the lightweight geometric classifier is updated.

\begin{table}[H] 
\centering
\footnotesize
\setlength{\tabcolsep}{3pt}
\caption{\textbf{Inference cost} on one H100 (GPU sections only), for one question on a new video (1\,q) and per
question when 12 questions share it (12\,q).}
\label{tab:supp_cost}
\begin{tabular}{@{}lccc@{}}
\toprule
Model & Params & GPU-s 1\,q & GPU-s 12\,q \\
\midrule
Qwen3.5-9B, zero-shot & 9\,B & 0.475 & 0.463 \\
Qwen2.5-VL-7B & 7\,B & 0.419 & 0.422 \\
CaMo-3B & 3\,B & 0.363 & 0.352 \\
CameraBench-SFT-7B & 7\,B & 0.415 & 0.404 \\
CamReasoner-7B & 7\,B & 1.353 & 1.251 \\
ShotVL-3B & 3\,B & 1.674 & 1.343 \\
ACaM-SFT-8B & 8\,B & 0.213 & 0.208 \\
CamSFT-8B & 8\,B & 1.375 & 0.083 \\
CamDistill-8B & 8\,B & 1.544 & 0.097 \\
Our SFT-9B & 9\,B & 0.099 & 0.015 \\
\midrule
\cvb & 0.44\,B & 0.661 & 0.054 \\
\bottomrule
\end{tabular}
\end{table}
\paragraph{Component timings.}
On one H100, CoTracker3 takes $0.22$ GPU-s per clip.
DA3 takes $0.35$ GPU-s, and the classifier takes $2$\,ms.
Per-stage and per-question timings are measured on different nodes.
GPT-4o is accessed through an API and is not timed.


\section{Data provenance and source ablations}
\label{supp:provenance}

\begin{table}[H]
\centering
\small
\caption{Data provenance and source relationships. NN is the percentage of evaluation items whose nearest training clip has a SigLIP cosine similarity above $0.95$. NN measures feature similarity, not a verified duplicate rate.}
\label{tab:supp_prov}
\adjustbox{max width=\linewidth}{\begin{tabular}{@{}llcl@{}}
\toprule
Set & Documented relationship & NN & Source or split status \\
\midrule
ShotBench-CM & Shared ACaM test clips; training uses other shots of the source videos & $\le0.9\%$ & same source \\
CameraBench & Shared ACaM test videos; training uses the same source folder & $\le2.0\%$ & same source \\
ACaM real (CMB / ShotBench src.) & Source relationships listed in the two rows above & $\le2.0\%$ & same source \\
ACaM real (other sources) & No documented source overlap & $\le1.4\%$ & different source \\
ACaM synthetic & Same synthetic family as the training data & $0\%$ & same generator \\
HV-A & Held-out shots from the ACaM training pools & 25--39\% & same source \\
HV-C, CC-Indep, CC-Seg & CamChoreo validation/test splits; training uses its train split & 8.6\% (HV-C) & same source \\
CineTechBench & No documented source overlap & $\le0.8\%$ & held-out \\
\bottomrule
\end{tabular}}
\end{table}

\begin{table}[H]
\centering
\small
\caption{Effect of removing selected training sources. We retrain \cvb after each removal. Values are accuracy differences from the full-data model, in percentage points, with paired 95\% CIs. CineTechBench uses all 118 questions with media.}
\label{tab:supp_srcrm}
\adjustbox{max width=\linewidth}{\begin{tabular}{@{}lccc@{}}
\toprule
Removed & ShotBench-CM & ACaM real & CineTechBench-118 \\
\midrule
Same-source folder (1{,}677 clips) & $0.0$ [$-1.2$, $+1.2$] & $-0.3$ [$-1.3$, $+0.7$] & $+0.7$ [$-0.4$, $+2.3$] \\
+ film shots (199) & $+0.5$ [$-0.4$, $+1.5$] & $-0.2$ [$-1.2$, $+0.9$] & $+0.7$ [$-0.4$, $+2.3$] \\
\bottomrule
\end{tabular}}
\end{table}

\section{Training data distribution}
\label{supp:coverage}

\begin{table}[H]
\centering
\small
\caption{Class coverage in the 8{,}629-clip training set. Total counts include multi-label clips. Single-label counts include clips with only the named class. A multi-label clip can contribute to several class totals.}
\label{tab:supp_cov}
\adjustbox{max width=\linewidth}{\begin{tabular}{@{}lrr|lrr@{}}
\toprule
Class & Total & Single-label & Class & Total & Single-label \\
\midrule
Static & 1{,}467 & 904 & Truck left / right & 944 / 1{,}014 & 576 / 592 \\
Push in & 1{,}330 & 692 & Pedestal up / down & 641 / 381 & 412 / 205 \\
Pull out & 964 & 592 & Zoom in / out & 221 / 203 & 128 / 105 \\
Pan left / right & 1{,}192 / 1{,}262 & 584 / 602 & Roll CW / CCW & 225 / 243 & 167 / 191 \\
Tilt up / down & 962 / 893 & 584 / 565 & Arc & 139 & 0 \\
 & & & Tracking & 451 & 0 \\
\bottomrule
\end{tabular}}
\end{table}

Tracking and arc occur only in multi-label CamChoreo training clips.
Neither class has single-label examples or examples from the film source.
All zoom-in and zoom-out training clips are real videos.
The film source contains 436 clips and covers static, push in, pull out, truck, and pedestal.

\section{Benchmark analyses}
\label{supp:results}

\begin{table}[H] 
\centering
\footnotesize
\setlength{\tabcolsep}{6pt}
\caption{\textbf{CameraBench AP per primitive}. All models in \cref{supp:results}.}
\label{tab:prim}
\begin{tabular}{@{}lccc@{}}
\toprule
Primitive & ACaM-SFT-8B & CameraBench-SFT-7B & \cvb \\
\midrule
Pan left  & 80.1 & 79.2 & \textbf{95.5} \\
Pan right  & 76.0 & 72.3 & \textbf{94.8} \\
Tilt up  & 73.5 & 71.1 & \textbf{90.0} \\
Tilt down & 49.1 & 51.7 & \textbf{89.7} \\
Truck left & 43.5 & 42.0 & \textbf{81.2} \\
Truck right  & 55.7 & 56.2 & \textbf{75.9} \\
Pedestal up  & 27.1 & 30.5 & \textbf{56.2} \\
Pedestal down & 38.2 & 42.3 & \textbf{76.6} \\
Push in & 79.2 & 78.9 & \textbf{94.2} \\
Pull out  & 19.3 & 44.4 & \textbf{69.4} \\
Zoom in  & 49.8 & 50.2 & \textbf{85.8} \\
Zoom out  & 57.5 & 60.4 & \textbf{91.0} \\
Roll CW  & 39.9 & 32.6 & \textbf{92.2} \\
Roll CCW  & 32.3 & 38.9 & \textbf{94.5} \\
Static  & \textbf{59.6} & 55.7 & 52.8 \\
\midrule
mAP & 52.0 & 53.7 & \textbf{82.7} \\
\bottomrule
\end{tabular}
\end{table}

\paragraph{Confidence intervals.}
\Cref{tab:supp_main_ci} reports confidence intervals for the benchmark results in \cref{tab:main}.
\begin{table}[H]
\centering
\small
\caption{95\% confidence intervals for the main benchmark results. Intervals are for accuracy (\%), except CameraBench, which uses mAP.}
\label{tab:supp_main_ci}
\begin{tabular}{@{}lc@{}}
\toprule
Evaluation & 95\% CI \\
\midrule
ShotBench-CM & $[84.8, 90.6]$ \\
ACaM real (813 questions) & $[87.3, 91.2]$ \\
ACaM synthetic & $[87.9, 91.1]$ \\
CineTechBench-81 & $[81.9, 95.1]$ \\
CameraBench mAP & $[80.6, 85.3]$ \\
\bottomrule
\end{tabular}
\end{table}

\paragraph{ACaM real by source.}
\Cref{tab:source} gives the individual-source scores and the five-source aggregate.
GPT-4o was evaluated only on CameraMotionBench and ShotBench.
\begin{table}[H]
\centering
\small
\caption{ACaM real accuracy (\%) for individual sources and the five-source set.
CMB = CameraMotionBench; SB = ShotBench-sourced; Self = self-collected; Favor = FavorBench; MB = MotionBench.
Parentheses give question counts. The combined CMB + SB results are in \cref{tab:main}.}
\label{tab:source}
\begin{tabular}{@{}lcccccc@{}}
\toprule
 & CMB & SB & Self & Favor & MB & All five \\
 & (454) & (359) & (217) & (213) & (142) & (1{,}385) \\
\midrule
GPT-4o & 64.3 & 43.2 & -- & -- & -- & -- \\
Qwen3.5-9B, zero-shot & 68.3 & 51.5 & 63.6 & 47.9 & 69.7 & 60.2 \\
Qwen2.5-VL-7B, zero-shot & 53.7 & 34.3 & 64.5 & 27.7 & 47.2 & 45.7 \\
ShotVL-3B & 47.4 & 50.1 & 63.1 & 32.4 & 45.8 & 48.1 \\
CaMo-3B & 42.1 & 30.6 & 59.9 & 24.4 & 50.0 & 40.0 \\
CameraBench-SFT-7B & 63.4 & 47.9 & 82.9 & 41.3 & 64.1 & 59.1 \\
CamReasoner-7B & 50.4 & 39.0 & 55.8 & 34.7 & 47.2 & 45.6 \\
ACaM-SFT-8B & 80.8 & 62.7 & \textbf{86.2} & \textbf{56.8} & \textbf{73.2} & 72.5 \\
CamSFT-8B & 69.2 & 71.3 & 61.8 & 15.5 & 36.6 & 57.0 \\
CamDistill-8B & 72.9 & 77.4 & 64.1 & 16.4 & 36.6 & 60.3 \\
Our SFT-9B & 77.3 & 61.1 & 77.6 & 46.0 & 69.7 & 67.6 \\
\midrule
\cvb & \textbf{89.1} & \textbf{89.5} & 69.1 & 31.1 & 50.1 & \textbf{73.1} \\
\bottomrule
\end{tabular}
\end{table}

FavorBench clips have a median duration of 10\,s, and $10\%$ are longer than 33\,s.
Some questions refer to a specific moment.
Of the 177 unique clips, 29 have multiple questions with different answers.
For example, the same clip can have ``backward movement'' and ``forward dolly'' as answers to different questions.
Some errors predict static or a motion occurring elsewhere in the clip.

\paragraph{Geometry methods on CameraBench.}
\label{supp:geobase}
The rule-based baselines in \cref{tab:eras} use frozen DA3 or VGGT estimates from the same 16 frames as \cvb.
Each primitive is scored by its corresponding first-to-last motion component.
The static score is the negative of the largest motion score.

We take the COLMAP, CUT3R, and MegaSaM results from the official CameraBench leaderboard.
For a constant prediction score, AP equals the positive-label rate.
MegaSaM's constant zoom scores therefore give AP values of $11.1$ for zoom in and $10.2$ for zoom out.

DA3 with fixed rules achieves AP of $83.5$ and $89.2$ on pan left and right.
AP is $85.5$ and $81.9$ on tilt up and down.
It is $90.1$ and $69.0$ on push in and pull out, and $82.8$ and $81.6$ on zoom in and out.
For the two truck directions, AP is $64.0$ and $74.7$.
The pedestal values are $53.3$ and $56.7$; the roll values are $64.4$ and $62.2$.
Static AP is $71.6$.
Compared with these fixed-rule scores, \cvb gains $27.8$ and $32.3$ AP points on clockwise and counterclockwise roll,
$17.2$ on truck left, and $19.9$ on pedestal down, using the \cvb scores in \cref{tab:prim}.
Static AP is lower than the DA3 rule baseline.
These differences compare the full \cvb system with DA3 and a fixed rule; they do not isolate the learned classifier.

\paragraph{CameraBench-Binary per primitive.}
\begin{table}[H]
\centering
\small
\caption{CameraBench-Binary AP for four additional VLM baselines.
The \cvb, ACaM-SFT-8B, and CameraBench-SFT-7B results are in \cref{tab:prim}.
Parentheses give the numbers of questions and Yes answers. Aggregate mAP is in \cref{tab:main}.
$^\ddagger$Uses 32 frames. $^\ast$Uses 16 frames, with score $\log p(\mathrm{Yes})-\log p(\mathrm{No})$.}
\label{tab:supp_cbprim}
\adjustbox{max width=\linewidth}{\begin{tabular}{@{}lcccc@{}}
\toprule
Primitive & Qwen3.5-9B & Qwen2.5-VL-7B & CaMo-3B$^\ddagger$ & GPT-4o$^\ast$ \\
\midrule
Pan left (512/79) & 75.6 & 50.4 & 47.6 & 47.5 \\
Pan right (512/77) & 67.5 & 52.5 & 49.0 & 45.2 \\
Pedestal down (430/37) & 29.8 & 30.6 & 29.8 & 31.4 \\
Pedestal up (430/29) & 17.5 & 18.0 & 12.1 & 21.7 \\
Pull out (549/53) & 26.1 & 16.1 & 14.2 & 28.6 \\
Push in (549/161) & 79.2 & 62.9 & 61.6 & 69.3 \\
Roll CW (470/42) & 35.8 & 20.0 & 15.3 & 45.9 \\
Roll CCW (470/48) & 44.9 & 27.7 & 22.3 & 32.5 \\
Static (966/94) & 39.4 & 16.6 & 29.0 & 26.1 \\
Tilt down (456/35) & 68.7 & 25.9 & 31.4 & 43.5 \\
Tilt up (458/58) & 70.6 & 53.2 & 47.3 & 57.8 \\
Truck left (488/56) & 32.4 & 32.0 & 28.2 & 24.4 \\
Truck right (487/77) & 47.6 & 32.0 & 28.5 & 40.7 \\
Zoom in (450/50) & 47.3 & 34.2 & 29.7 & 33.0 \\
Zoom out (452/46) & 52.5 & 35.1 & 28.9 & 37.2 \\
\bottomrule
\end{tabular}}
\end{table}
\cvb reaches $96.0$ mAUC on CameraBench-Binary.

GPT-4o achieves ROC-AUC of $81.0$ and $83.6$ on the two pan directions, compared with $70.9$ and $77.5$ on truck.
Tilt scores $84.0$ and $84.1$, compared with $76.1$ and $82.3$ for pedestal.
Zoom out scores $80.2$, compared with $66.3$ for pull out.
For the other zoom/dolly pair, push in achieves $81.0$ ROC-AUC and zoom in achieves $76.7$.

\paragraph{Held-out CamChoreo test clips.}
\begin{table}[H]
\centering
\small
\caption{Component ablations on the CamChoreo test split under our question protocol.
Our SFT-9B and \cvb are reference rows for the ablations. These are not the official CamChoreo temporal scores.
CC-Indep uses clip-level questions; CC-Seg uses segment-level questions.
Accuracy and twin error are percentages. Twin error uses only questions with a look-alike alternative.}
\label{tab:supp_cc}
\begin{tabular}{@{}lcccc@{}}
\toprule
 & CC-Indep acc & CC-Indep twin & CC-Seg acc & CC-Seg twin \\
 & (820) & (601) & (1{,}869) & (1{,}397) \\
\midrule
Our SFT-9B & 70.0 & 19.7 & 67.4 & 19.0 \\
RGB only & 49.7 & 18.9 & 47.5 & 19.9 \\
2D motion only & 77.1 & 14.3 & 77.3 & 13.1 \\
3D only, no temporal model & 83.1 & 7.1 & 80.2 & 8.4 \\
3D only + temporal CNN & 82.5 & 7.9 & 82.2 & 7.9 \\
2D + 3D & 83.5 & 8.9 & 82.7 & 9.3 \\
\cvb & 83.1 & 7.8 & 84.1 & 8.5 \\
+ RGB & 81.4 & 10.0 & 80.4 & 10.6 \\
\bottomrule
\end{tabular}
\end{table}
The paired 95\% CIs for the accuracy gain over our SFT-9B are $[9.8,16.2]$ points on CC-Indep and $[14.4,19.0]$ points on CC-Seg.
The corresponding intervals for the reduction in twin error are $[8.8,14.8]$ and $[8.3,12.5]$ points.

Compared with the 2D-only model, the 3D-only model with a temporal CNN improves accuracy by $5.4$ percentage points on CC-Indep and $4.9$ on CC-Seg.
Twin error decreases by $6.4$ and $5.2$ points, respectively.
For the 3D-only model, adding the temporal CNN improves CC-Seg accuracy by $2.0$ points (95\% CI: $1.1$--$2.8$).
CC-Indep accuracy changes from $83.1\%$ to $82.5\%$.
\section{CineTechBench}
\label{supp:cinetech}

CineTechBench provides media for 118 of its 128 camera-motion items.
The atomic subset excludes 37 items with crane or combinational labels.
Crane labels omit direction and include lifts, horizontal motion, and complex paths.
Combinational labels describe multiple motions.

\begin{table}[H]
\centering
\small
\caption{Accuracy (\%) on all 118 CineTechBench items with media, including crane and combinational labels.
Brackets indicate 95\% CIs.}
\label{tab:supp_ct}
\begin{tabular}{@{}lc@{}}
\toprule
Model & All 118 \\
\midrule
GPT-4o (our run) & 44.1 \\
Qwen3.5-9B, zero-shot & 54.2 \\
Qwen2.5-VL-7B, zero-shot & 47.5 \\
ShotVL-3B & 29.7 \\
CaMo-3B & 38.1 \\
CameraBench-SFT-7B & 57.6 \\
CamReasoner-7B & 41.5 \\
ACaM-SFT-8B & 55.1 \\
CamSFT-8B & 55.1 \\
CamDistill-8B & 54.2 \\
Our SFT-9B & 60.7 \\
Our SFT-9B + linear DA3 + VGGT evidence & 64.4 \\
Our SFT-9B + per-segment evidence head & 57.3 \\
\midrule
\cvb & \textbf{68.4} [60.2, 76.6] \\
\bottomrule
\end{tabular}
\end{table}

\paragraph{Our SFT-9B variants.}
\Cref{tab:supp_ct_variants} compares two variants of our SFT-9B on the 81-item subset.
For our SFT-9B, the 95\% accuracy CI is $67.1$--$80.7\%$.
The paired 95\% CI for \cvb minus our SFT-9B is $4.9$--$24.7$ percentage points.

\begin{table}[H]
\centering
\small
\caption{Our SFT-9B variants on CineTechBench-81.
Accuracy is in percent. Differences are \cvb minus each variant, in percentage points.
Brackets show 95\% CIs; difference CIs are paired.}
\label{tab:supp_ct_variants}
\adjustbox{max width=\linewidth}{\begin{tabular}{@{}lcc@{}}
\toprule
Our SFT-9B variant & Accuracy & \cvb $-$ variant \\
\midrule
Linear DA3 + VGGT evidence & 79.0 [72.4, 85.2] & $+9.9$ [$+1.2$, $+18.5$] \\
Per-segment evidence head & 75.7 & $+13.2$ [$+4.5$, $+21.4$] \\
\bottomrule
\end{tabular}}
\end{table}

\begin{table}[H]
\centering
\small
\caption{\cvb accuracy (\%) by answer label on CineTechBench-81.
Values are means over three training runs. $n$ is the number of items.}
\label{tab:supp_ct_label}
\adjustbox{max width=\linewidth}{\begin{tabular}{@{}lcc|lcc@{}}
\toprule
Label & n & Acc & Label & n & Acc \\
\midrule
Dolly in & 11 & 100 & Pan left & 6 & 83.3 \\
Fixed & 10 & 100 & Zoom in & 5 & 66.7 \\
Dolly out & 8 & 95.8 & Tilt down & 5 & 80.0 \\
Tracking & 8 & 50.0 & Truck right & 4 & 100 \\
Pan right & 8 & 100 & Truck left & 3 & 100 \\
Tilt up & 7 & 100 & Roll CW / CCW & 2 / 2 & 100 \\
 & & & Zoom out & 2 & 50.0 \\
\bottomrule
\end{tabular}}
\end{table}

\section{VLM input controls}
\label{supp:robust}

\paragraph{Repeated-frame inputs.}
We repeat the middle frame of each clip across the input sequence.
\Cref{tab:supp_frametest} compares full-video and repeated-frame accuracy for six fine-tuned or RL-trained VLMs.
\begin{table}[H]
\centering
\small
\caption{Full-video and repeated-frame accuracy (\%).
Parentheses give the change in percentage points.
An asterisk indicates that the paired 95\% CI includes zero.
CJ-Synth videos are encoded at 4\,fps. Our SFT-9B uses one training run.}
\label{tab:supp_frametest}
\adjustbox{max width=\linewidth}{\begin{tabular}{@{}llcc@{}}
\toprule
Model & Training & CJ-Synth & ShotBench-CM \\
\midrule
Our SFT-9B & SFT & $52.8\to23.4$ ($-29.6$) & $61.6\to35.6$ ($-26.1$) \\
ACaM-SFT-8B & SFT & $56.8\to17.7$ ($-39.1$) & $60.6\to33.6$ ($-26.9$) \\
CamSFT-8B & SFT & $59.0\to0.0$ ($-59.0$) & $65.5\to14.2$ ($-51.3$) \\
CamDistill-8B & SFT + distillation & $65.3\to0.0$ ($-65.3$) & $72.2\to14.2$ ($-58.0$) \\
CamReasoner-7B & RL & $31.2\to25.2$ ($-6.0$) & $37.1\to33.2$ ($-3.9^*$) \\
ShotVL-3B & SFT + GRPO & $21.6\to18.8$ ($-2.8$) & $52.2\to47.2$ ($-5.0^*$) \\
\bottomrule
\end{tabular}}
\end{table}
Using only the first and last frames reduces ShotBench-CM accuracy by $15$--$19$ percentage points for the tested fine-tuned models.
\Cref{tab:supp_blind} evaluates two additional conditions: no image and an unrelated image.
\begin{table}[H]
\centering
\small
\setlength{\tabcolsep}{4pt}
\caption{Accuracy (\%) with no image or an unrelated image.
ShotBench-CM full-video and repeated-frame baselines are in \cref{tab:supp_frametest}.
ACaM real includes all four input conditions.
$^\dagger$These models generate descriptions without the question.
Descriptions are matched to the answer options.}
\label{tab:supp_blind}
\begin{tabular}{@{}lcccccc@{}}
\toprule
 & \multicolumn{2}{c}{ShotBench-CM} & \multicolumn{4}{c}{ACaM real} \\
\cmidrule(lr){2-3}\cmidrule(l){4-7}
Model & None & Unrelated & Full & Middle & None & Unrelated \\
\midrule
Our SFT-9B & 32.3 & 33.8 & 69.5 & 38.1 & 35.1 & 34.2 \\
ACaM-SFT-8B & 39.2 & 30.8 & 72.8 & 37.6 & 38.5 & 35.4 \\
CamReasoner-7B & 27.4 & 28.9 & 45.4 & 34.8 & 27.8 & 33.5 \\
\midrule
CamSFT-8B$^\dagger$ & 7.5 & 14.2 & 70.1 & 18.6 & 6.5 & 18.6 \\
CamDistill-8B$^\dagger$ & 1.1 & 14.2 & 74.9 & 18.6 & 4.7 & 18.6 \\
\bottomrule
\end{tabular}
\end{table}
For one training run of our SFT-9B, the benchmark pipeline achieves $65.5\%$ accuracy on ShotBench-CM and $72.3\%$ on ACaM real.
For the same run, the input-control pipeline scores $3.9$ and $2.8$ percentage points lower, respectively.
Our SFT-9B results in \cref{tab:main} are averaged over three training runs.

Our SFT-9B and ACaM-SFT-8B receive the question.
Without images, they achieve $32.3$--$39.2\%$ accuracy, a drop of $21.4$--$34.4$ percentage points.
Unrelated-image accuracy differs from repeated-frame accuracy by less than $4$ percentage points.
When a static option is available, the two models choose it on $99$--$100\%$ of items.

CamSFT-8B and CamDistill-8B output static descriptions for every repeated-frame or unrelated-image input.
Their accuracy equals the proportion of static items.
Without images, CamSFT-8B always describes pan right, and CamDistill-8B always describes zoom in.
Each model's accuracy equals the proportion of items with that answer.
CamReasoner-7B loses $3.9$--$17.6$ percentage points across the three input perturbations.

We do not evaluate long videos containing multiple shots.

\section{VLM diagnostics}
\label{supp:vlm}

\paragraph{Training frame count.}
We train our SFT-9B with 64 frames instead of 16.
Accuracy on the held-out ACaM evaluation increases by $0.7$ percentage points.
The difference is not statistically significant.

\paragraph{Parallax sensitivity.}
The median CoTracker track residual of the translating clip serves as a parallax proxy.
We divide the 468 CJ-Synth pairs into five bins by this proxy.
We fit a logistic regression of twin error on parallax, with pair type as a fixed effect.
Confidence intervals use scene-level bootstrap resampling.

\cvb is the positive control. Its estimated slope is $-0.55$ [$-0.89$, $-0.22$].
Our SFT-9B has a slope of $+0.06$ [$-0.02$, $+0.15$]; its CI includes zero.
The slopes for CamSFT-8B and CamDistill-8B are $-0.10$ [$-0.19$, $-0.03$]
and $-0.16$ [$-0.31$, $-0.05$], respectively.
Their estimated slopes have smaller magnitudes than \cvb's.
The optical-flow residual after homography fitting is a second parallax proxy.
It does not reproduce the expected trend for \cvb and is not used to interpret VLM results.

\paragraph{Linear probing.}
A linear probe classifies the paired motion types from our SFT-9B decision-state features.
The probes are used only for representation analysis.
Five-fold cross-validation groups all clips from each scene in the same fold.
Our SFT-9B probe accuracy is $86.5\%$ [$84.0$, $89.1$].
Probing \cvb features under the same protocol yields $98.3\%$ accuracy.
Motion-type information is linearly decodable from these representations.
Answer-level results are in \cref{tab:twins}.

%% file: sec/g9_cjsynth.tex
\section{CJ-Synth}
\label{supp:cjsynth}

\paragraph{How CJ-Synth is built.}
Standard benchmarks rarely require parallax. So they cannot show whether a model separates look-alike motions.
CJ-Synth isolates this one property. Each procedural scene is filmed with three pairs of motions. The pairs are pan
and truck, tilt and pedestal, and zoom and dolly. The two members of a pair are matched so that the object at the
image centre changes in the same way. They differ only in how near and far points move relative to each other. This
difference is the parallax (\cref{fig:supp_cjsynth}). Every question offers both members of the pair among four
options. So appearance alone cannot answer it. The test set has 78 scenes and 936 questions.

\IfFileExists{fig/supp_cjsynth.pdf}{%
\begin{figure}[!htbp]
\centering
\includegraphics[width=\textwidth]{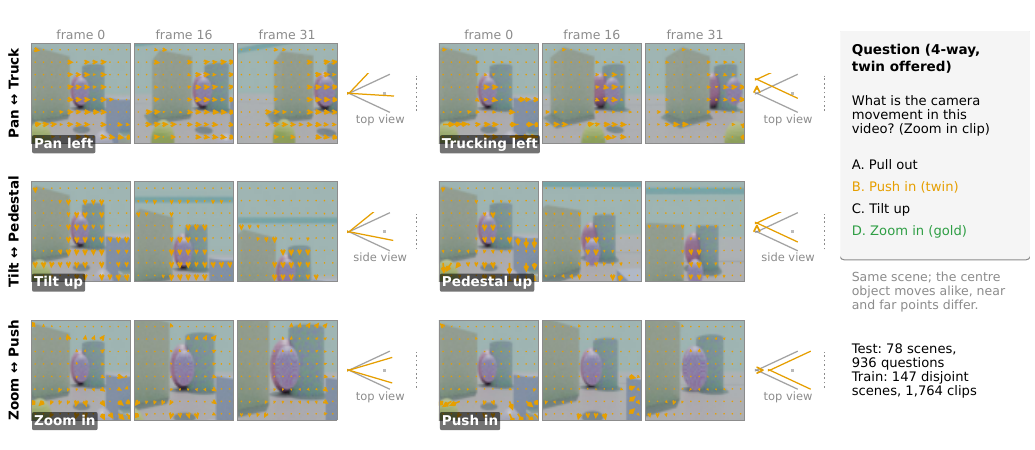}
\caption{\textbf{CJ-Synth look-alike pairs.} One procedural scene, three pairs (rows), pan/truck, tilt/pedestal,
zoom/push-in. Frames 0, 16 and 31 with optical flow (one arrow scale per row) and the camera path seen from above or the
side. The centre object moves in the same way for both members. Near and far points do not. Right, a real question
with the twin always offered. The scene is the first test scene. No model in this paper is trained on CJ-Synth.}
\label{fig:supp_cjsynth}
\end{figure}}{%
\begin{figure}[!htbp]
\centering
\fbox{\parbox{0.9\textwidth}{\centering\vspace{2em}CJ-Synth figure in preparation (fig/supp\_cjsynth.pdf)\vspace{2em}}}
\caption{\textbf{CJ-Synth look-alike pairs} (placeholder).}
\label{fig:supp_cjsynth}
\end{figure}}

\input{sec/g10_motionfield}

%% file: sec/g10_motionfield.tex
\section{The image motion of a moving camera}
\label{supp:motionfield}

This section derives \cref{eq:pan_truck_motion} from the projection in \cref{eq:perspective_projection}
(\cref{fig:camera-math}). It then extends the result to all camera motions. We assume a static scene, a fixed
principal point and equal horizontal and vertical focal lengths. Image positions $(x,y)$ are measured from the
principal point. $(v_x,v_y)$ is the image velocity of a point. Time derivatives are written as
$\mathrm{d}/\mathrm{d}t$.

\begin{figure}[t]
\centering
\includegraphics[width=\linewidth]{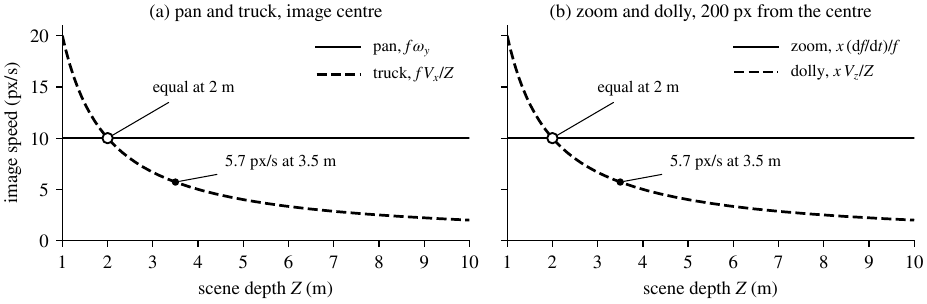}
\caption{\textbf{Image speed against scene depth for the look-alike pairs} ($f=1000$\,px). (a)~A pan with
$\omega_y=0.01$\,rad/s and a truck with $V_x=0.02$\,m/s. (b)~A zoom with $(\mathrm{d}f/\mathrm{d}t)/f=0.05$\,s$^{-1}$
and a dolly with $V_z=0.1$\,m/s, for a point $200$\,px from the image centre. In each pair the two motions agree at
one depth. Only the translation changes with depth.}
\label{fig:supp_parallax}
\end{figure}

\paragraph{Image velocity of a point that moves relative to the camera.}
Let the point move by $(\Delta X,\Delta Z)$ relative to the camera in a short time $\Delta t$. By
\cref{eq:perspective_projection} its image position changes by
\begin{equation}
\Delta x \;=\; f\,\frac{X+\Delta X}{Z+\Delta Z}-f\,\frac{X}{Z}
\;=\; f\,\frac{Z\,\Delta X-X\,\Delta Z}{Z\,(Z+\Delta Z)} .
\end{equation}
We divide by $\Delta t$ and let $\Delta t\to 0$. This gives the image velocity
\begin{equation}
v_x \;=\; \frac{f}{Z^{2}}\Big(Z\,\frac{\mathrm{d}X}{\mathrm{d}t}-X\,\frac{\mathrm{d}Z}{\mathrm{d}t}\Big)
\;=\; \frac{f}{Z}\,\frac{\mathrm{d}X}{\mathrm{d}t}-\frac{x}{Z}\,\frac{\mathrm{d}Z}{\mathrm{d}t},
\qquad
v_y \;=\; \frac{f}{Z}\,\frac{\mathrm{d}Y}{\mathrm{d}t}-\frac{y}{Z}\,\frac{\mathrm{d}Z}{\mathrm{d}t}.
\label{eq:supp_vel}
\end{equation}
The second form uses $fX/Z^{2}=x/Z$. The first term is the sideways motion of the point. The second term shows that
a change of depth alone also moves the point in the image. A point that comes closer moves away from the centre, in
proportion to its offset $x$.

\paragraph{Translation.}
Let the camera translate with velocity $\mathbf{V}=(V_x,V_y,V_z)$. In a static scene, every point
$\mathbf{P}=(X,Y,Z)$ then moves with $\mathrm{d}\mathbf{P}/\mathrm{d}t=-\mathbf{V}$ relative to the camera.
\Cref{eq:supp_vel} becomes
\begin{equation}
v_x \;=\; -\frac{f}{Z}\,V_x+\frac{x}{Z}\,V_z, \qquad v_y \;=\; -\frac{f}{Z}\,V_y+\frac{y}{Z}\,V_z .
\label{eq:supp_trans}
\end{equation}
A truck to the right ($V_x>0$) gives $v_x=-f\,V_x/Z$. This is the truck term of \cref{eq:pan_truck_motion}. The
image moves to the left, and near points move faster than far ones. A dolly in ($V_z>0$) gives
$(v_x,v_y)=(x,y)\,V_z/Z$. This is an expansion from the image centre, and its rate also depends on depth. As a check,
take $f=1000$\,px and a point at $X=1$\,m and $Z=5$\,m. It projects to $x=200$\,px. Move the camera $1$\,cm to the
right in $0.1$\,s. The point is now at $X=0.99$\,m and projects to $x=198$\,px. It moved $-2$\,px, or $-20$\,px/s.
\Cref{eq:supp_trans} gives the same value, $-(1000/5)\times 0.1=-20$\,px/s.

\paragraph{Rotation.}
Let the camera rotate with angular velocity $\boldsymbol{\omega}=(\omega_x,\omega_y,\omega_z)$. A static point
$\mathbf{P}$ then moves with $\mathrm{d}\mathbf{P}/\mathrm{d}t=-\boldsymbol{\omega}\times\mathbf{P}$ relative to the
camera. A pan has $\boldsymbol{\omega}=(0,\omega_y,0)$, so $\mathrm{d}X/\mathrm{d}t=-Z\,\omega_y$ and
$\mathrm{d}Z/\mathrm{d}t=X\,\omega_y$. We put this into \cref{eq:supp_vel} and use $X/Z=x/f$.
\begin{equation}
v_x \;=\; \frac{f}{Z}\,(-Z\,\omega_y)-\frac{x}{Z}\,(X\,\omega_y) \;=\; -\Big(f+\frac{x^{2}}{f}\Big)\,\omega_y .
\label{eq:supp_pan}
\end{equation}
The depth $Z$ cancels. The image motion of a pan depends on the image position. It does not depend on the distance
of the point. Near the image centre it is $-f\,\omega_y$, the pan term of \cref{eq:pan_truck_motion}. The depth
cancels in the same way for tilt and roll.

\paragraph{Focal length.}
A zoom moves neither the camera nor the point. It only changes $f$ in \cref{eq:perspective_projection}, and $X/Z$
stays fixed. So
\begin{equation}
v_x \;=\; \frac{X}{Z}\,\frac{\mathrm{d}f}{\mathrm{d}t} \;=\; \frac{x}{f}\,\frac{\mathrm{d}f}{\mathrm{d}t}, \qquad
v_y \;=\; \frac{y}{f}\,\frac{\mathrm{d}f}{\mathrm{d}t} .
\label{eq:supp_zoom}
\end{equation}
This is also an expansion from the image centre, but it does not depend on depth.

\paragraph{The full field.}
We add the three parts for both image coordinates and get
\begin{equation}
\begin{bmatrix}v_x\\ v_y\end{bmatrix} \;=\; \frac{1}{Z}\,A(x,y)\,\mathbf{V} \;+\; B(x,y)\,\boldsymbol{\omega} \;+\;
\frac{1}{f}\,\frac{\mathrm{d}f}{\mathrm{d}t}\begin{bmatrix}x\\ y\end{bmatrix},
\qquad
A=\begin{bmatrix}-f&0&x\\ 0&-f&y\end{bmatrix},
\quad
B=\begin{bmatrix}xy/f&-(f+x^{2}/f)&y\\ f+y^{2}/f&-xy/f&-x\end{bmatrix}.
\label{eq:supp_full}
\end{equation}
The matrices only collect \cref{eq:supp_trans,eq:supp_pan} and the matching terms for the vertical axis and for
roll. They add no new assumption. \Cref{tab:supp_sources} lists the three sources.

\begin{table}[!htbp]
\centering
\small
\caption{\textbf{The three sources of image motion in \cref{eq:supp_full}.} Only translation depends on depth.}
\label{tab:supp_sources}
\begin{tabular}{@{}llll@{}}
\toprule
Source & Term & Depends on depth & Camera motions \\
\midrule
Translation & $\tfrac{1}{Z}A\,\mathbf{V}$ & yes, through $1/Z$ & truck, pedestal, dolly \\
Rotation & $B\,\boldsymbol{\omega}$ & no & pan, tilt, roll \\
Focal change & $\tfrac{1}{f}\tfrac{\mathrm{d}f}{\mathrm{d}t}(x,y)^{\top}$ & no & zoom \\
\bottomrule
\end{tabular}
\end{table}

\paragraph{Why the look-alike pairs need parallax.}
By \cref{eq:pan_truck_motion}, a pan and a truck both move the image to the left near the centre. The two speeds are
equal for every point at depth $Z=V_x/\omega_y$. Take $f=1000$\,px, $\omega_y=0.01$\,rad/s and $V_x=0.02$\,m/s. Both
motions give $10$\,px/s at $2$\,m. At $3.5$\,m the truck gives $5.7$\,px/s, and the pan still gives $10$
(\cref{fig:supp_parallax}a). So the two members of the pair move the image in the same direction. Only the change of
image speed with depth tells them apart. This change is the parallax. Zoom and dolly behave in the same way
(\cref{fig:supp_parallax}b). The zoom term $(x/f)\,\mathrm{d}f/\mathrm{d}t$ has no depth, and the dolly term
$x\,V_z/Z$ has. Some scenes are close to a plane that faces the camera. Then all points share one depth, and a dolly
becomes a uniform scaling of the image, like a zoom. \cvb still confuses the two in this case.

Real shots often combine these motions. Arc and tracking also depend on the path of the camera around a subject.
One term of \cref{eq:supp_full} does not decide them.